\documentclass[10pt,twocolumn,letterpaper]{article}

\usepackage[pagenumbers]{cvpr} 

\definecolor{cvprblue}{rgb}{0.21,0.49,0.74}
\usepackage[pagebackref,breaklinks,colorlinks,allcolors=cvprblue]{hyperref}
\usepackage{multirow} 
\usepackage[table]{xcolor}
\usepackage{amsthm}
\usepackage{amssymb}
\usepackage{amsthm}
\usepackage{bbm}
\usepackage{tabularx}
\usepackage{listings}

\def\confName{CVPR}
\def\confYear{2027}

\title{Agent-Controlled Visual Memory for Video Generation}

\author{
    \begin{tabular}{ccc}
        \normalfont\mdseries SUNGHEON JEONG &
        \normalfont\mdseries RYOZO MASUKAWA &
        \normalfont\mdseries SANGGEON YUN
    \end{tabular}
    \\[0.7em]
    \begin{tabular}{cc}
        \normalfont\mdseries MOHSEN IMANI
    \end{tabular}
    \\[1.0em]
    \begin{tabular}{c}
        University of California, Irvine \\
        {\tt\small sungheoj@uci.edu}
    \end{tabular}
}

\begin{document}
    \maketitle
    \begin{abstract} 
    Long-horizon video generation requires planning and reasoning across many steps, which current video generators do not provide. Given a text prompt, they generate a clip, but they cannot decide what should happen next or which earlier content should follow in terms of context. Language-model agents plan and reason well, yet they cannot generate video themselves. The two have been difficult to combine because the agent operates in language while generation takes place in the visual domain, which leaves the agent no direct control over what the generator produces. We find this control in memory, which long-horizon video generators already use to carry past frames forward. Memory is visual content that the generator conditions on, yet it can be selected and annotated in language. We propose an agent-controlled visual memory framework for long-horizon video generation. Given an abstract or compositional prompt, the agent first plans the video as a sequence of segments, each with an explicit subgoal that leads toward the final goal, and writes the prompt for each segment. Prompts alone, however, give the generator too little control, and segments generated from them drift apart in identity, action, and appearance. We therefore store each generated segment in memory as a pair of frames and text describing what they show. Before each segment, the agent reads the text of its memories, reasons about which characters, objects, or actions must carry over, and passes the corresponding frames to the generator with a short instruction on what to take from each. Memory thus becomes the interface through which the agent's planning and reasoning directly shape the generated video, allowing a single abstract prompt to be realized as a coherent long video. Experiments on ST-Bench, VideoMemory, and LoCoT2V-Bench show that a single prompt is realized as a coherent long video where characters, objects, and scenes stay consistent across segments.
\end{abstract}
    \section{Introduction}
    \label{sec:introduction}
    
    Long-horizon video generation is a planning and reasoning problem as much as a synthesis one. Consider a prompt such as ``a detective solves a theft at a dinner party.'' Producing this video requires deciding which events happen in which order, which guests must reappear, and which earlier clue must be shown again when the case is solved. Current video generators synthesize a clip from a text prompt but make none of these decisions. Language-model agents plan and reason well, and a natural combination lets the agent split the goal into segments and write a prompt for each~\cite{li2024anim,lin2023videodirectorgpt}. The agent, however, operates in language while generation takes place in the visual domain, so it reaches the generator only through text, either as prompts or as reference images rendered from text descriptions~\cite{zhuang2024vlogger,long2024videostudio}. A prompt can state what a segment should show but not what the characters, objects, and places established in earlier segments look like~\cite{tewel2024training,zhou2024storydiffusion}. Segments generated this way follow their prompts individually yet drift apart in identity, action, and appearance, and the agent has no direct means to correct them.

    A visual interface to the generator already exists in the form of memory. Generators keep frames from earlier segments and condition each new segment on them~\cite{guo2025long,zhang2025storymem}, so what a prompt cannot state reaches the generator directly. What this interface carries, however, is decided by fixed rules or learned similarity rather than by the agent. Existing mechanisms keep recent frames, sometimes together with the first frame, or retrieve the ones closest in camera viewpoint or features, and condition on the selected frames as whole images~\cite{henschel2025streamingt2v,zhang2025packing,yu2025context,cai2026mixture}. Deciding what memory should carry is a reasoning problem that such criteria cannot solve. When the detective reveals the clue, the clue may appear in several earlier frames, it may have changed since it was first seen, and every frame that shows it also shows a background, a pose, and a layout that the new segment should not copy. A selection criterion cannot tell which observation to use, which state of the object is current, or what to take from the chosen frame. Memory also keeps what was generated whether or not it shows what the plan required, so an error in one segment is carried into the next. A later segment can then repeat an earlier scene instead of following the plan, or build on content that was wrong or never kept.

    We propose an agent-controlled visual memory framework that treats long-horizon video generation as goal-conditioned decisions over memory. The framework works in two stages. First, the agent plans the video as a sequence of segments, each with a subgoal that states what the segment must achieve and a prompt that describes it. Second, the agent generates the segments one at a time in a closed loop of loading, generating, verifying, and storing. Before each segment, it reads the text of the entries in memory, reasons about which characters, objects, and states must carry over, and loads the corresponding frames as references, each with a one-line instruction in the prompt on what to take from it, such as the appearance of the clue but not its place on the table. After the generator produces the segment, the agent verifies it against its subgoal and instructions. It revises the prompt or the references when the segment fails, and revises the remaining plan when repeated attempts fail. Once the segment passes, the agent stores its frames in memory, each paired with text that states the subgoal it achieved and what it shows, so that later segments can search memory through the text while the frame keeps the visual detail. The subgoals thus define the states the video must reach, and memory keeps a verified record of the states it has reached.

    Viewing generation this way turns memory into the interface between language and vision. Each entry is read by the agent as text and given to the generator as a frame, so the agent reasons over the whole history in language while its decisions reach the generator in the visual form the generator follows. This split is essential in our experiments, since passing the same entries as text instead of frames makes the generator fail verification more often and reach fewer goals. The view also changes what a long video is built from. Instead of a fixed sequence of prompts, the video becomes a sequence of states that the agent sets as subgoals, reaches through generation, and records only after checking them, so the plan, the memory, and the video stay consistent with each other. Because the agent acts through the memory that memory-based generators already condition on, the framework needs no training of the generator and can be extended with other modules that read and write the same memory.

    We evaluate on ST-Bench, VideoMemory, and LoCoT2V-Bench, giving our framework only a single prompt for the whole video. It outperforms prior methods on all three, in cross-shot consistency on ST-Bench and VideoMemory and in prompt alignment on LoCoT2V-Bench, ahead of methods given shot-level prompts and of commercial systems such as Sora2 and Kling 3.0. These gains come from how the agent uses memory. Before each segment it reasons about what must carry over and recalls the frame that shows it, often from far back in the video rather than the most recent one, and it keeps only segments that reach their subgoal. Ablations confirm that replacing this choice with fixed rules, removing verification, or passing memory as text each lowers the share of segments that reach their goal.
    \section{Related Work}
    \label{sec:related_work}

    \textbf{Long-Horizon Video Generation.}
        Long video generators keep a memory of past frames and condition each new part of the video on it. StreamingT2V~\cite{henschel2025streamingt2v} uses the last frames of the preceding chunk and a fixed anchor frame, and FramePack~\cite{zhang2025packing} compresses older frames more strongly the farther back they lie. Context-as-Memory~\cite{yu2025context} retrieves stored frames whose camera view overlaps the frames to be generated, and Mixture of Contexts~\cite{cai2026mixture} routes each query to the earlier chunks most similar to it. For multi-shot video, LCT~\cite{guo2025long} attends across all shots of a scene, and StoryMem~\cite{zhang2025storymem} keeps keyframes selected by CLIP similarity in a memory of fixed anchors and recent frames. In all of these methods, memory is chosen by recency, camera geometry, or similarity, no reasoning decides what the next segment needs from the past, and nothing checks whether what is stored shows what was intended. In our framework, an agent reasons over the plan to decide for each segment which earlier frames to load and what to take from each, and stores a segment only after verifying it.
    
    \textbf{Language Agents.}
        Language-model agents carry out long tasks by planning, reasoning over many steps, and revising what they do. Plan-and-Act~\cite{erdogan2025plan} separates a planner that writes high-level plans from an executor that carries them out on long web tasks, Agent S2~\cite{agashe2025agent} revises its plan after each subgoal while operating a computer, A-Mem~\cite{xu2026mem} keeps its memory as linked notes that it updates, and SDP~\cite{jeong2026state} has an agent state the world state it intends to reach, act toward it, and verify the result before it continues. These abilities, however, have no direct bridge to video generation. Agents act through text, code, or interface actions, so when a language model is used for video, it only writes the input of the generator. VideoDirectorGPT~\cite{lin2023videodirectorgpt} turns a prompt into scene descriptions and entity layouts once before generation and never sees the frames it produces, so it cannot revise the plan or correct what the frames show. Our framework provides this bridge. The agent follows the same loop of stating a target, acting, and verifying, with a subgoal for each segment, visual memory as the way to reach the generator, and verification before a segment enters memory.
    
    \textbf{Reference-Conditioned Video Generation.}
        Reference images give a generator appearance that text cannot specify. ConsisID~\cite{yuan2025identity} preserves the identity of a reference face, Video Alchemist~\cite{chen2025multi} binds each reference image to a subject word in the prompt, Phantom~\cite{liu2025phantom} aligns reference images and text from text-image-video triplets, and VACE~\cite{jiang2025vace} handles reference-to-video generation within a unified condition interface. In these methods, references come without an instruction. The generator is not told why each reference is given or what to take from it, so each reference is used as a whole or tied only to the name of its subject, and the generator may carry over the rest of the image as well. In our framework, the agent selects each reference from memory, states what to take from it, and verifies after generation that the segment took what was asked, generating it again when it did not.
    \begin{figure*}[t]
    \centering
    \includegraphics[width=\linewidth]{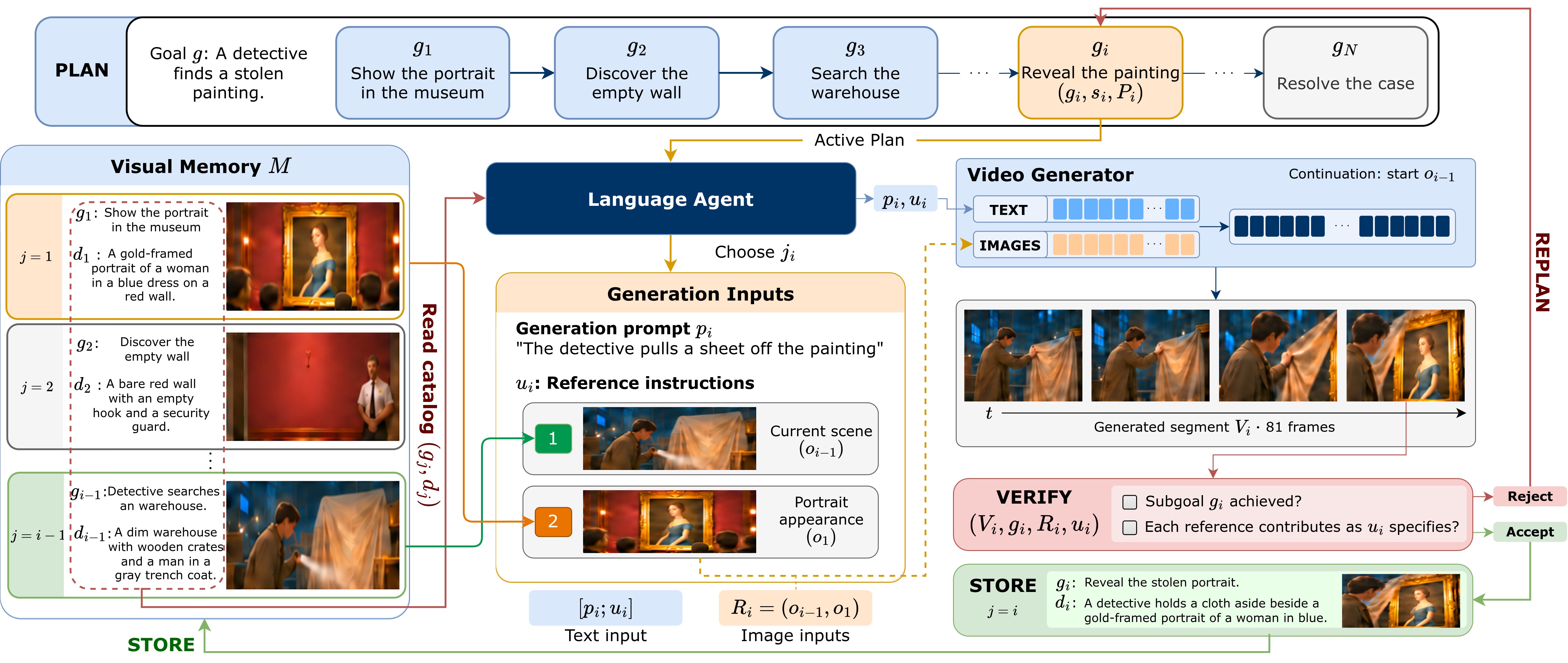}
    \caption{
        Overview of the framework on the goal ``A detective finds a stolen painting''. For the active segment with subgoal $g_i$, the agent reads the textual keys $(g_j,d_j)$ of the memory $\mathcal{M}$, loads the previous frame and the portrait from segment 1 as $R_i=(o_{i-1},o_1)$ with one instruction each in $u_i$, and the frozen generator produces $V_i$ from $[p_i;u_i]$ and $R_i$. An accepted segment is stored as entry $i$, and a rejected one is retried, leading to \textsc{Replan} after $T$ failures.
    }
    \label{fig:agent_arch}
\end{figure*}

\section{Agent-Controlled Visual Memory}
    \label{sec:method}
    
    We present an agent-controlled visual memory framework that treats long-horizon video generation as goal-conditioned decisions over memory (Fig.~\ref{fig:agent_arch}). Given a single prompt, the agent first plans the video as a sequence of segments, each with a subgoal that states what the segment must achieve (\textsc{Plan}). Each segment is then produced in a closed loop around the generator. The agent reads a memory of earlier frames through their textual keys and loads the frames that the segment needs with a one-line instruction for each (\textsc{Load}). The frozen generator produces the segment (\textsc{Generate}), and the agent checks it against its subgoal and instructions (\textsc{Verify}) and stores it in memory once it passes (\textsc{Store}). When repeated attempts fail, the agent revises the remaining plan (\textsc{Replan}). Neither the agent nor the generator is trained.

    \subsection{Problem Formulation}
        \label{sec:problem_formulation}
    
        The task is to realize a long-horizon goal $g$, given as a single text prompt, as a video. The agent plans $g$ as segments $1,\ldots,N$, each with a subgoal $g_i$ that states what must be true when the segment ends. The generator produces one segment $V_i$ of fixed length at a time, either continuing from the last frame $o_{i-1}$ of the preceding segment or beginning a new shot. The task succeeds when the concatenated video $V_1,\ldots,V_N$ satisfies $g$.
    
        The previous frame alone is not enough. A segment may need a person who appeared several segments earlier or an object as it was before a change, which only earlier frames show. We therefore condition the generator on earlier frames chosen by the agent,
        \begin{equation}
            V_i
            \sim
            p_{\theta}
            \left(
                V_i
                \mid
                [\,p_i;\,u_i\,],\,o_{i-1},\,R_i
            \right),
            \quad
            u_i=(u_{i1},\ldots,u_{iK_i}),
            \label{eq:memory_conditioned_generation}
        \end{equation}
        where $p_i$ is the prompt for $g_i$, $R_i=(r_{i1},\ldots,r_{iK_i})$ is an ordered list of at most $B$ earlier frames, and $u_{ik}$ is a one-line statement of what $r_{ik}$ should contribute, appended to $p_i$ to form $[\,p_i;\,u_i\,]$. The previous frame is always the first reference $r_{i1}$, and it also serves as the start frame unless the segment begins a new shot.
    
        The agent's part of the task is a sequence of decisions. It reads and writes text only, so it chooses $R_i$ and writes $p_i$ and $u_i$ from textual descriptions of earlier frames. A verifier returns $a_i\in\{0,1\}$, which is $1$ when $V_i$ reaches $g_i$ and takes from each frame what $u_i$ states. The agent's objective is to plan the segments and make these choices so that every segment is accepted and the video satisfies $g$.

    \subsection{Goal-Conditioned Planning}
        Before any segment is generated, the agent turns the goal into a sequence of subgoals, the states the video must reach, on which every later step is conditioned. Given $g$, \textsc{Plan} returns a sequence of $N$ segments,
        \begin{equation}
            \Pi=\bigl((g_i,\,s_i,\,P_i)\bigr)_{i=1}^{N},
            \label{eq:plan}
        \end{equation}
        where each segment is described in three parts. The subgoal $g_i$ is what must be true when the segment ends, such as ``the detective reveals the stolen painting''. The prompt $s_i$ describes how the segment looks, with the appearance of every person, object, and place it shows, and the plan also marks whether the segment begins a new shot. The recall list $P_i$ names the earlier segments whose result the segment needs. Each subgoal holds a single action, since the generator produces segments of fixed length, and $N$ follows the task when it is given and is chosen by the agent otherwise. \textsc{Load} chooses references for $g_i$, \textsc{Verify} accepts a segment only if it reaches $g_i$, and \textsc{Replan} revises the subgoals that cannot be reached.
    
        The recall lists decide how memory will be used before any frame exists. Each entry of $P_i$ names an earlier segment and states what to take from it. In Fig.~\ref{fig:agent_arch}, the segment that reveals the painting recalls segment 1 for ``the appearance of the portrait'', since the warehouse no longer shows it. The lists refer to what earlier segments are planned to show, and during generation the frame stored for a recalled segment supplies what the plan expected from it. The agent receives $P_i$ when it chooses the references of segment $i$, and the previous segment is never listed because it is always used.

    \subsection{Text-Keyed Visual Memory}
        \label{sec:memory_operations}
    
        The memory is a set of key-value entries, where the key is text and the value is a frame. The key has two parts. The first is the subgoal $g_j$ of the segment that produced the frame, which lets the agent find a frame by its role in the plan, such as the result of the third segment. The second is a description $d_j$ written from the frame alone, which lets the agent find a frame by what it shows, such as an object that the plan never mentioned. The entry is
        \begin{equation}
            m_j=(j,\,g_j,\,d_j,\,o_j),
            \qquad
            \mathcal{M}_{i-1}=\{m_j: j<i\},
            \label{eq:memory_bank}
        \end{equation}
        where $j$ is the identifier by which the agent refers to the entry. A later state of an object never overwrites an earlier entry, so the agent can ask for an object as it was before a modification.
    
        One generation step is a closed loop around the generator. The agent reads the memory and chooses references, the generator produces a segment, and the agent checks the result and decides what to keep,
        \begin{equation}
            \begin{aligned}
                \mathcal{M}_{i-1}
                &\xrightarrow{\textsc{Load}}
                (p_i,R_i,u_i)
                \xrightarrow[o_{i-1}]{\textsc{Generate}}
                V_i \\
                &\xrightarrow{\textsc{Verify}}
                o_i
                \xrightarrow{\textsc{Store}}
                \mathcal{M}_i.
            \end{aligned}
            \label{eq:memory_generation_loop}
        \end{equation}
        Every reference therefore comes from a frame that was stored after it was checked.
    
        The first decision is which frames to load and what to take from each. \textsc{Load} receives the subgoal $g_i$, the prompt $s_i$ and the recalled entries $P_i$ that the plan assigned to the segment, the description of the previous frame, and the full textual catalog $\mathcal{C}_{i-1}=\{(j,g_j,d_j): m_j\in\mathcal{M}_{i-1}\}$, with no retrieval model in between, so that every selection is the agent's own decision. It returns the final prompt together with an ordered list of at most $B$ entries and one line for each,
        \begin{equation}
            \begin{aligned}
                (p_i,\,J_i,\,u_i)
                &= \operatorname{Agent}
                (g_i,\,s_i,\,P_i,\,d_{i-1},\,\mathcal{C}_{i-1}), \\
                J_i &= (i-1,\,j_2,\ldots,j_{K_i}),
                \quad r_{ik}=o_{J_{ik}}.
            \end{aligned}
            \label{eq:load}
        \end{equation}
        After the previous frame, the agent adds the entries recalled by the plan unless the previous frame already shows them, and it may add other entries that the segment needs.
    
        The prompt states what the segment must show, and each line states only what its frame contributes. Separating the two keeps a frame from carrying over what the segment should change, such as a pose or a place. \textsc{Generate} produces the segment by Eq.~\eqref{eq:memory_conditioned_generation} with each line added to the prompt as ``Reference $k$: $u_{ik}$'', and the same lines later tell the verifier what each frame should have contributed.

\begin{table*}[t]
    \centering
    \caption{Results on VideoMemory~\cite{zhou2026videomemory} over stories of 4, 8, and 12 shots. Ours uses one prompt per story.}
    \label{tab:videomemory}
    \resizebox{0.75\linewidth}{!}{
    \begin{tabular}{l cccc cccc cccc}
        \toprule
        & \multicolumn{4}{c}{Character Consistency $\uparrow$} & \multicolumn{4}{c}{Prop Consistency $\uparrow$} & \multicolumn{4}{c}{Background Consistency $\uparrow$} \\
        \cmidrule(lr){2-5} \cmidrule(lr){6-9} \cmidrule(lr){10-13}
        Method & 4 & 8 & 12 & Avg. & 4 & 8 & 12 & Avg. & 4 & 8 & 12 & Avg. \\
        \midrule
        Wan2.2~\cite{wan2025wan} & 0.34 & - & - & - & 0.48 & - & - & - & 0.25 & - & - & - \\
        EchoShot~\cite{wang2026echoshot} & 0.45 & 0.44 & - & - & 0.59 & 0.51 & - & - & 0.54 & 0.37 & - & - \\
        IC-LoRA + Wan2.2~\cite{huang2024context} & 0.42 & 0.55 & 0.43 & 0.47 & 0.50 & 0.44 & 0.34 & 0.43 & 0.31 & 0.33 & 0.29 & 0.31 \\
        StoryDiffusion + Wan2.2~\cite{zhou2024storydiffusion} & 0.53 & 0.62 & 0.46 & 0.54 & 0.43 & 0.47 & 0.52 & 0.47 & 0.51 & 0.40 & 0.36 & 0.42 \\
        VGoT + Wan2.2 ~\cite{zheng2024videogen} & 0.59 & 0.53 & 0.60 & 0.57 & 0.48 & 0.22 & 0.24 & 0.31 & 0.53 & 0.36 & 0.47 & 0.45 \\
        VideoMemory~\cite{zhou2026videomemory} & 0.61 & 0.65 & 0.64 & 0.63 & 0.69 & 0.50 & 0.55 & 0.58 & 0.71 & 0.72 & 0.73 & 0.72 \\
        \midrule
        Ours & \textbf{0.65} & \textbf{0.68} & \textbf{0.68} & \textbf{0.67} & \textbf{0.77} & \textbf{0.61} & \textbf{0.64} & \textbf{0.67} & \textbf{0.76} & \textbf{0.81} & \textbf{0.78} & \textbf{0.78} \\
        \bottomrule
    \end{tabular}}
\end{table*}

    \subsection{Closed-Loop Verification}
        \label{sec:verification}
    
        The second decision is whether to accept a segment, and it decides what later segments can build on. \textsc{Verify} sees the frames of $V_i$, its last frame $o_i$, and the loaded frames, and returns
        \begin{equation}
            a_i=\operatorname{Verify}\bigl(V_i,\,g_i,\,R_i,\,u_i\bigr)\in\{0,1\}.
            \label{eq:verify}
        \end{equation}
        The segment is accepted only if two conditions hold. The first holds only if every action, entity, and end state named in $g_i$ is clearly visible, and an action counts only if it takes place after the first frame. The second holds if each reference contributed what its line states without carrying over what the subgoal does not want. Through the second condition, the lines that the generator reads only as part of its prompt become requirements that each segment must meet.
    
        A rejected segment is not stored but generated again. The agent retries the segment with every failed attempt and the reason given by the verifier in view, and changes $p_i$, $J_i$, or $u_i$ rather than repeating them. A segment can fail because the prompt was unclear, because the wrong frame was loaded, or because a line asked for too much, and each retry lets the agent correct the decision that caused the failure.
    
        The plan itself is revised when a segment cannot be made. After $T$ failed attempts, \textsc{Replan} receives $g$, the subgoals completed so far, the failed segment with its prompt and the reason from the verifier, the remaining planned segments, and the current frame. It replaces the failed segment with one that a single segment can achieve, such as a simpler action or a different framing, and adjusts the later segments to fit while keeping their number. \textsc{Replan} is applied a fixed number of times per video.
    
        \textsc{Store} adds an accepted segment to memory with a description written from its last frame rather than from its subgoal, so that the key records what was actually produced,
        \begin{equation}
            d_i=\operatorname{Describe}(o_i),
            \;
            \mathcal{M}_i=\mathcal{M}_{i-1}\cup\{(i,\,g_i,\,d_i,\,o_i)\}.
            \label{eq:store}
        \end{equation}
        If a segment still fails after replanning, the agent keeps its best attempt so that the video can continue, and stores it in the same way.
    \section{Experiments}
    \label{sec:experiments}

    We evaluate on ST-Bench (30 stories, 300 shots)~\cite{zhang2025storymem}, VideoMemory (54 stories)~\cite{zhou2026videomemory}, and LoCoT2V-Bench (234 prompts)~\cite{zheng2025locot2v}. Our framework receives a single prompt for the whole video and plans its own segments. The agent and the verifier are Qwen3.8-27B~\cite{qwen38} with fixed prompts, and the generator is StoryMem~\cite{zhang2025storymem} on Wan2.2-I2V-A14B~\cite{wan2025wan} with segments of 81 frames at 16\,fps. The agent loads at most $B=8$ frames per segment, retries a segment up to $T=5$ times, and revises the plan at most once per video.

    \subsection{Long Videos from a Single Prompt}
        \label{sec:single_sentence}
    
        The three benchmarks test complementary demands of long-horizon generation, namely keeping a multi-shot story consistent on ST-Bench, preserving a character, prop, or background through changing scenes on VideoMemory, and realizing a long and complex prompt on LoCoT2V-Bench. Across all three, our framework improves what depends on decisions over memory, namely following the prompt and keeping entities consistent over long gaps, while the visual quality stays that of the generator.

        On ST-Bench, the agent recovers the structure of the story by itself. It receives only the story overview, yet it follows the story more closely and keeps it more consistent than baselines that are given every shot prompt (Table~\ref{tab:stbench}). StoryMem shares our generator and its conditioning on earlier frames, so the gap between the two isolates what the agent adds. This gap is largest on the most similar shot pairs, 0.628 against 0.534, mostly the same person or place returning far apart, which our agent reaches by loading frames from three or more segments back for about half of its selections.

        On VideoMemory, the agent keeps an entity unchanged even when everything around it changes. Every story moves a character, a prop, or a background through new scenes, so the entity must be recalled from an earlier shot rather than continued from the last one. Our method is the most consistent for all three kinds of entities at every story length, with average consistencies of 0.67, 0.67, and 0.78 (Table~\ref{tab:videomemory}). The gain over VideoMemory is largest for props, 0.67 against 0.58, since a prop is often absent for several shots and can only be restored by loading the frame where it was last seen.
    
        On LoCoT2V-Bench, planning turns a long and dense prompt into a video that realizes it. Our method obtains the highest overall alignment, fine-grained alignment, and HERD among all methods, including the commercial Sora2 and Kling 3.0 (Table~\ref{tab:locot2v}). These metrics reward a video that shows every event of the prompt and carries its narrative, which our agent secures by turning the prompt into subgoals and verifying each segment against them. Perceptual and dynamic quality stay within the range of the other methods, which shows that the gains come from control over the generator rather than from a stronger generator.

\begin{table}[t]
    \centering
    \caption{
        Results on ST-Bench~\cite{zhang2025storymem}. Ours uses only the story-level prompt, so single-shot prompt following is not reported.
    }
    \label{tab:stbench}
    \resizebox{\linewidth}{!}{
    \begin{tabular}{lcccc}
        \toprule
        & & Prompt Following & \multicolumn{2}{c}{Cross-shot Consistency} \\
        \cmidrule(lr){3-3} \cmidrule(lr){4-5}
        Method & Aesthetic & Global & Overall & Top-10 \\
        \midrule
        Wan2.2-T2V~\cite{wan2025wan} & \textbf{0.645} & 0.217 & 0.394 & 0.425 \\
        + StoryDiffusion~\cite{zhou2024storydiffusion} & 0.609 & 0.229 & 0.460 & 0.473 \\
        + IC-LoRA~\cite{huang2024context} & 0.570 & 0.213 & 0.411 & 0.430 \\
        HoloCine~\cite{meng2026holocine} & 0.565 & 0.220 & 0.463 & 0.501 \\
        StoryMem~\cite{zhang2025storymem} & 0.613 & 0.229 & 0.507 & 0.534 \\
        \midrule
        Ours & 0.636 & \textbf{0.239} & \textbf{0.560} & \textbf{0.628} \\
        \bottomrule
    \end{tabular}}
\end{table}

\begin{table*}[t]
    \centering
    \caption{
        Results on LoCoT2V-Bench~\cite{zheng2025locot2v} against the direct-input methods, which receive the original prompt alone.
    }
    \label{tab:locot2v}
    \resizebox{0.6\linewidth}{!}{
    \begin{tabular}{lccccccc}
        \toprule
        & Perceptual & \multicolumn{2}{c}{Text-Video Alignment} & \multicolumn{2}{c}{Temporal Quality} & & Dynamic \\
        \cmidrule(lr){3-4} \cmidrule(lr){5-6}
        Method & Quality & OA & FGA & CC & BC & HERD & Quality \\
        \midrule
        CausVid~\cite{yin2025slow} & 69.23 & 44.96 & 26.73 & 45.97 & 98.98 & 68.53 & 58.06 \\
        FIFO-Diffusion~\cite{kim2024fifo} & 70.94 & 13.89 & 9.94 & 20.26 & 98.08 & 66.87 & 53.72 \\
        SkyReels-V2~\cite{chen2025skyreels} & 70.43 & 52.80 & 38.25 & 29.19 & 98.97 & 79.56 & 60.24 \\
        Vlogger~\cite{zhuang2024vlogger} & 62.96 & 37.29 & 29.47 & 23.11 & 95.64 & 60.23 & 41.37 \\
        VGoT~\cite{zheng2024videogen} & 82.73 & 49.64 & 29.71 & 32.66 & 99.44 & 67.89 & 59.83 \\
        SANA-Video ~\cite{chen2026sana}& 73.99 & 41.75 & 26.19 & 28.17 & 98.52 & 70.68 & 59.30 \\
        LongLive~\cite{yang2025longlive} & 80.51 & 55.50 & 36.15 & 54.92 & 99.18 & 81.30 & 61.52 \\
        LongSANA~\cite{chen2026sana} & 84.11 & 38.06 & 21.52 & 39.28 & 99.53 & 78.70 & 59.73 \\
        LongCat-Video~\cite{meituanlongcatteam2025longcatvideotechnicalreport} & 77.75 & 65.59 & 51.01 & 42.08 & 98.31 & 84.80 & 59.29 \\
        Sora2~\cite{sora2} & 66.59 & 69.64 & 54.09 & 45.40 & 99.10 & 86.42 & 64.78 \\
        Seedance 1.5-Pro~\cite{seedance2025seedance} & 70.71 & 67.58 & 47.17 & 38.25 & 99.13 & 86.41 & 57.21 \\
        Kling 3.0~\cite{kling3} & 70.26 & 73.08 & 56.94 & 36.97 & 98.96 & 87.47 & 56.16 \\
        \midrule
        Ours & 74.33 & \textbf{78.90} & \textbf{65.13} & 42.21 & 98.43 & \textbf{88.37} & 57.57 \\
        \bottomrule
    \end{tabular}}
\end{table*}

\begin{table*}[t]
    \centering
    \caption{Ablation results on ST-Bench~\cite{zhang2025storymem}, VideoMemory~\cite{zhou2026videomemory}, and LoCoT2V-Bench~\cite{zheng2025locot2v}.}
    \label{tab:ablation}
    \setlength{\tabcolsep}{4pt}
    \resizebox{\textwidth}{!}{%
        \begin{tabular}{l*{14}{c}}
            \toprule
            & \multicolumn{4}{c}{ST-Bench}
            & \multicolumn{5}{c}{VideoMemory}
            & \multicolumn{5}{c}{LoCoT2V-Bench} \\
            \cmidrule(lr){2-5}
            \cmidrule(lr){6-10}
            \cmidrule(lr){11-15}
            Method
            & Global & Overall & Goal (\%) & Forced (\%)
            & Character & Prop & Background & Goal (\%) & Forced (\%)
            & PQ & FGA & HERD & Goal (\%) & Forced (\%) \\
            \midrule
            Ours
            & 0.238 & 0.5898 & 87.4 & 3.2
            & 0.647 & 0.722 & 0.713 & 81.1 & 3.2
            & 0.7444 & 0.6629 & 0.8944 & 87.8 & 5.8 \\
            \midrule
            Previous frame only
            & 0.217 & 0.5666 & 86.3 & 4.2
            & 0.618 & 0.693 & 0.725 & 73.7 & 7.4
            & 0.745 & 0.6347 & 0.8167 & 92.1 & 2.2 \\
            Recent frames (rule)
            & 0.2276 & 0.5571 & 91.6 & 4.1
            & 0.564 & 0.717 & 0.718 & 78.9 & 9.5
            & 0.737 & 0.6195 & 0.8593 & 87.8 & 5.8 \\
            Most similar frames (rule)
            & 0.2255 & 0.5493 & 91.6 & 3.4
            & 0.593 & 0.718 & 0.724 & 80 & 5.3
            & 0.7388 & 0.6202 & 0.8389 & 91.4 & 5 \\
            w/o verification
            & 0.2355 & 0.5979 & 74.7 & n/a
            & 0.658 & 0.736 & 0.741 & 63.2 & n/a
            & 0.7447 & 0.6837 & 0.8611 & 80.6 & n/a \\
            w/o replanning
            & 0.2404 & 0.5808 & 83.3 & 10.5
            & 0.651 & 0.694 & 0.732 & 74.7 & 12.6
            & 0.7498 & 0.6603 & 0.8481 & 81.5 & 7.2 \\
            Text memory
            & 0.2397 & 0.621 & 76.8 & 9.5
            & 0.637 & 0.761 & 0.726 & 57.9 & 22.1
            & 0.7539 & 0.6456 & 0.8741 & 83.6 & 7.2 \\
            \bottomrule
        \end{tabular}%
    }
\end{table*}

\begin{figure*}[t]
    \centering
    \includegraphics[width=\linewidth]{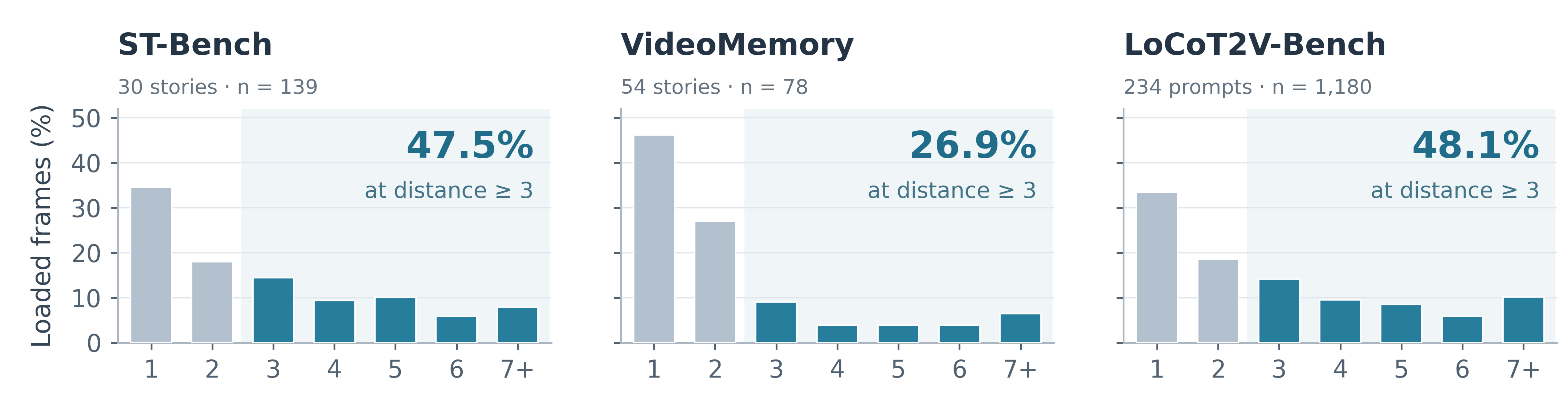}
    \caption{
        Distance of loaded memory frames measured backward from the previous segment, pooled across shot changes and continuations. Highlighted percentages show the share at distance three or greater.
    }
    \label{fig:frame_distance}
\end{figure*}

    \subsection{Ablation Study}
        \label{sec:ablation}
        
        We ablate three aspects of agent-controlled memory: which frames are loaded, how verification and replanning affect generation, and whether memory reaches the generator as frames or text. Each setting starts from the same plan and first segment as the full method and changes only the component being tested. We evaluate on subsets of 10 stories from ST-Bench, 13 from VideoMemory, and 18 prompts from LoCoT2V-Bench (Table~\ref{tab:ablation}).

        Besides the benchmark metrics, we measure whether each segment reaches its planned goal. A vision-language judge with a neutral prompt, separate from the verifier, evaluates every kept segment $k \geq 2$ against the subgoal $g_k$ of the original plan, so all settings are evaluated against the same targets even after replanning. Let $\mathcal{K}$ denote these segments. We report two percentages,
        \begin{equation}
            \begin{aligned}
                \mathrm{Goal}
                &= \frac{100}{|\mathcal{K}|}
                \sum_{k \in \mathcal{K}}
                \mathbb{1}\left[\,\mathrm{judge}(V_k,g_k)\,\right], \\
                \mathrm{Forced}
                &= 100\,\frac{|\mathcal{K}_{\mathrm{forced}}|}{|\mathcal{K}|},
            \end{aligned}
            \label{eq:goal_forced}
        \end{equation}
        where $\mathcal{K}_{\mathrm{forced}}$ contains segments kept despite failing verification after all allowed retries and replanning. Forced is not applicable when verification is removed. These measures complement the benchmark metrics: a segment may preserve the appearance of earlier shots without performing its planned action, so high consistency alone does not establish that the story progresses as intended.
        
        \textbf{Memory selection.}
            We test whether the agent's reasoning selects memories that recency or similarity alone would miss. We replace its selection with the previous frame alone, the most recent frames, or frames whose descriptions are most similar to the segment, keeping the agent's prompt and matching the number of references for the latter two. The main observation is that higher Goal does not necessarily lead to a more coherent video. Recent and similar frames raise Goal on ST-Bench while reducing cross-shot consistency, and all three alternatives match or exceed Goal on LoCoT2V-Bench while lowering FGA and HERD. Goal checks each segment against its own subgoal, whereas the benchmark metrics also assess consistency across shots or alignment with the full prompt. A segment can therefore perform its requested action while failing to preserve the appearance of an earlier entity or details needed by the broader story. On VideoMemory, all three alternatives lower both character consistency and Goal, suggesting that recalling the right visual content also helps achieve the segment's target when it depends on a recurring entity. The benefit of agent selection is thus most evident in connecting each segment to the relevant past, which local goal completion alone does not fully measure.        
            
        \textbf{Verification and replanning.}
            We test whether checking generated segments and revising failed plans help the video reach its intended goals. Without verification, the first attempt of every segment is kept. Goal falls on all three benchmarks, even though cross-shot consistency on ST-Bench and all three consistency metrics on VideoMemory rise. FGA on LoCoT2V-Bench also rises while HERD falls. These results show that visual consistency and prompt alignment alone do not establish that the planned actions occurred. A segment may preserve an entity's appearance or depict the requested scene without completing the action, which verification explicitly checks. Its benefit is therefore in enforcing the planned progression rather than uniformly improving the benchmark scores. Replanning addresses failures that remain after retries. Removing it lowers Goal and raises Forced on all three benchmarks, with Forced more than tripling on ST-Bench and VideoMemory. Retrying the prompt and references under an unchanged subgoal is thus not always sufficient. Revising the plan gives the generator an achievable step, while the increase in Goal, measured against the original plan, suggests that these revisions preserve the intended outcome.
    
        \textbf{Form of memory.}
            We test whether the selected memories need to reach the generator as images or whether their textual descriptions suffice. The agent loads the same entries, but each reference except the previous frame is replaced by its stored description in the prompt. Goal falls and Forced rises on all three benchmarks, with the largest change on VideoMemory, where Goal drops from 81.1\% to 57.9\%. Several benchmark scores nevertheless improve, including cross-shot consistency on ST-Bench and prop and background consistency on VideoMemory. Text can therefore retain enough information for some measures of visual similarity while losing details needed to realize the planned segment. A description names the content to recall but leaves the generator to reconstruct its appearance, which may omit or change details present in the stored frame. These results support using text for the agent and frames for the generator's conditioning, allowing visual content to reach generation without being reduced to its description.

\begin{figure*}[t]
    \centering
    \includegraphics[width=0.96\linewidth]{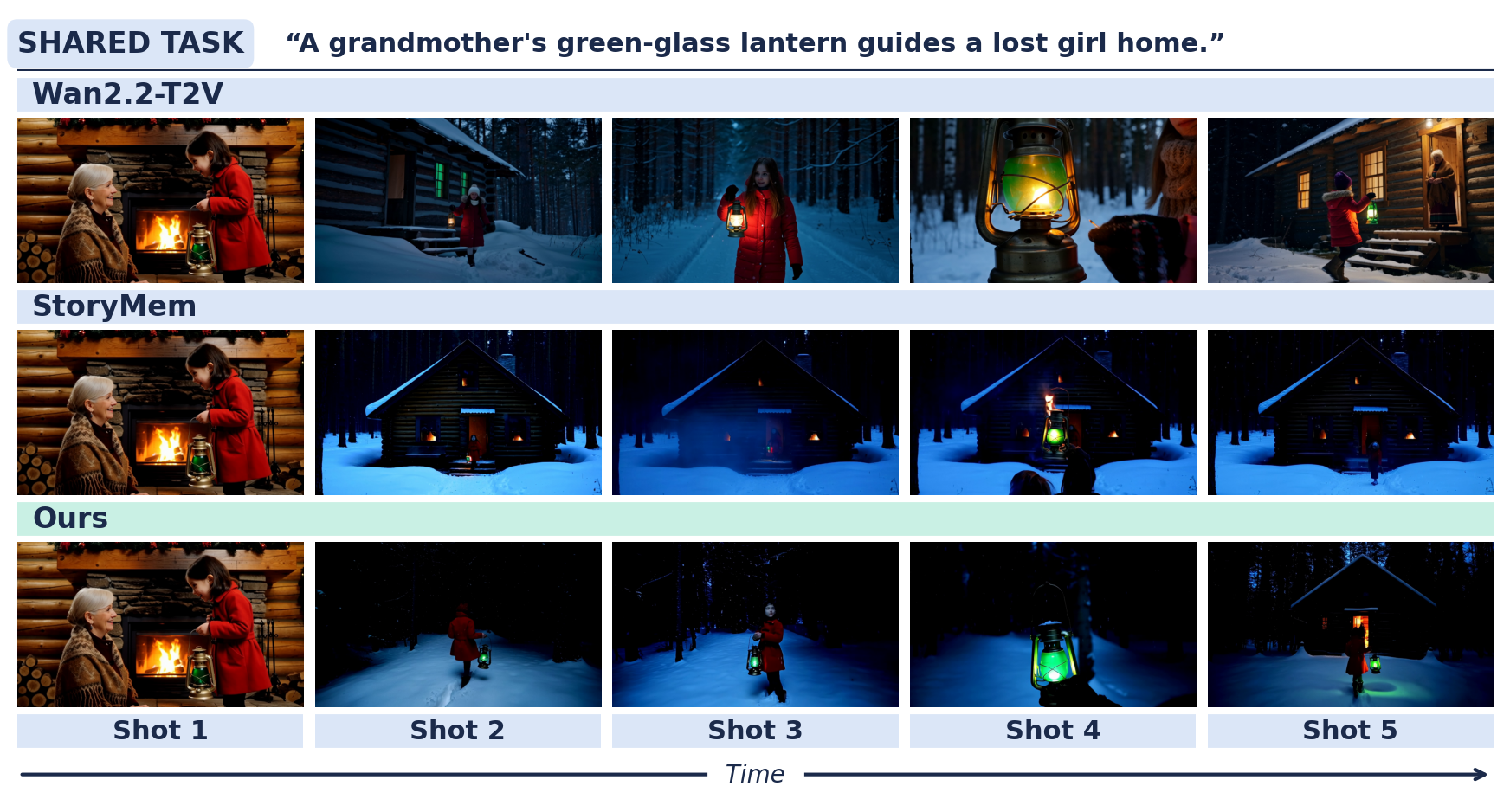}
    \caption{Qualitative comparison. All methods start from the same first shot and receive the same shot prompts from our plan.}
    \label{fig:examples}
\end{figure*}

\begin{table}[t]
    \centering
    \caption{How the agent uses memory on the full benchmarks. On Relevance compares the text of each memory with the segment by TF-IDF cosine.}
    \label{tab:memory_use}
    \resizebox{\linewidth}{!}{
    \begin{tabular}{llccc}
        \toprule
        & & ST-Bench & VideoMemory & LoCoT2V \\
        \midrule
        \multirow{3}{*}{Loop} & Kept segments & 270 & 378 & 1877 \\
        & Attempts per segment & 1.63 & 1.89 & 1.94 \\
        & Forced segments (\%) & 2.2 & 4.2 & 5.7 \\
        \midrule
        \multirow{5}{*}{Memory use} & Segments that load a frame (\%) & 46.7 & 19.3 & 54.6 \\
        & \quad after a cut (\%) & 52.4 & 20.9 & 57.1 \\
        & \quad in a continuation (\%) & 27.4 & 3.0 & 48.0 \\
        & Loaded frames 3+ segments back (\%) & 47.5 & 26.9 & 48.1 \\
        & Planned recalls loaded (\%) & 100 & 97.0 & 98.9 \\
        \midrule
        \multirow{4}{*}{Relevance} & Similarity, loaded / left & 0.223 / 0.155 & 0.294 / 0.216 & 0.218 / 0.136 \\
        & Loaded more relevant (\%) & 79 & 75 & 79 \\
        & Rank of a loaded frame & 0.74 & 0.76 & 0.75 \\
        & Same as similarity / recency rule (\%) & 45 / 28 & 57 / 43 & 56 / 29 \\
        \bottomrule
    \end{tabular}}
\end{table}

    \subsection{How the Agent Uses Memory}
        \label{sec:memory_use}
    
        We analyze generation traces on the full benchmarks to understand when the agent consults earlier memory, how far back it reaches, and whether its selections differ from recency and textual similarity rules. We also examine whether it follows its planned recalls and how many generation attempts the loop requires (Table~\ref{tab:memory_use}).
    
        The agent loads additional frames more often after a shot change than during a continuation on all three benchmarks. This pattern is consistent with the role of memory in restoring content that the previous frame no longer shows. Its use is not limited to shot changes, however. On LoCoT2V-Bench, the agent also loads additional frames in 48.0\% of continuations, suggesting that continuing the current shot can still require earlier content. Memory selection therefore responds to more than whether the video begins a new shot.
    
        The agent's selections extend beyond recent observations (Fig.~\ref{fig:frame_distance}). Pooling references across shot changes and continuations, 47.5\% of loaded frames on ST-Bench and 48.1\% on LoCoT2V-Bench lie at least three segments before the previous segment. This share is lower on VideoMemory at 26.9\%, showing that the extent of distant recall varies across benchmarks. The agent also loads nearly all planned recalls (Table~\ref{tab:memory_use}), connecting the dependencies established before generation to the visual references used during generation.
        
        To examine whether these choices reduce to textual similarity, we compare each memory's text with the segment using TF-IDF cosine similarity. Selected memories tend to be more similar than those left out, but their overlap with the similarity rule is only 45\% to 57\%, and overlap with the recency rule is lower still. The agent thus selects textually relevant content without reproducing either rule. Together with the memory-selection ablation, this supports reasoning over the plan as a useful basis for choosing references beyond recency or surface similarity alone.
    
        The loop requires fewer than two generation attempts per segment on average, while 2.2\% to 5.7\% of kept segments remain forced after retries and replanning. Most segments therefore pass verification within the allowed budget, although these acceptance statistics do not replace the independent Goal evaluation.

    \section{Discussion}
    \label{sec:discussion}

    Our framework can still make errors, but each error is visible and can be controlled directly. The verifier is a vision-language model whose judgments can be wrong on fine details, and the generator does not always carry over everything that the agent asks it to take from a frame. Because every decision of the agent is written in text, including the plan, the chosen frames, the line for each frame, and the reason for each rejection, such an error can be traced to the step that caused it. It can then be corrected at that step, for instance by rewriting the line for a frame or the instruction given to the verifier, without retraining any model. We expect a generator trained on the per-frame instructions that the agent writes to reduce generation failures.
    
    Beyond correcting errors, memory bridges language agents and video generation, and this bridge lets the framework be extended without modifying the generator. Each memory entry is read by the agent as text and given to the generator as a frame, so any module that works in language can act on generation by reading and writing the same entries. We expect that critics adding criteria to verification, planners revising the story at a coarser level, and retrieval over external images adding entries to memory can each join the loop in this way. We believe this makes agent-controlled memory a promising foundation for long-horizon video generation that improves as language agents improve.
    
\section{Conclusion}
    \label{sec:conclusion}
    
    Long-horizon video generation needs planning and reasoning that video generators do not have, and language-model agents have both but cannot generate video. We connect the two through memory, which generators already condition on and which an agent can read and select in language. The agent plans a single prompt into segments with explicit subgoals, loads the frames each segment needs with an instruction on what to take from them, verifies every segment against its subgoal, and stores what passes as frames paired with text. Across ST-Bench, VideoMemory, and LoCoT2V-Bench, this turns one prompt into a long video that keeps its characters, objects, and scenes while the story moves forward, and the ablations and the analysis of the agent's choices show that verification, replanning, and reasoning over visual memory each contribute. Memory thus becomes the interface through which an agent controls a video generator, without changing the generator itself.

    \section*{Acknowledgement}
        This work was supported in part by the DARPA Young Faculty Award, the National Science Foundation (NSF) under Grants \#2127780, \#2319198, \#2321840, \#2312517, and \#2235472, the Semiconductor Research Corporation (SRC), the Office of Naval Research through the Young Investigator Program Award, and Grants \#N00014-21-1-2225 and N00014-24-1-2547, Army Research Office Grant \#W911NF2410360. Additionally, support was provided by the Air Force Office of Scientific Research under Award \#FA9550-22-1-0253.
    {
    
        \small
        \bibliographystyle{ieeenat_fullname}
        \bibliography{main}
    }
\end{document}